%% file: main.tex
\documentclass[10pt,twocolumn,letterpaper]{article}

\usepackage{cvpr}              

\input{preamble}

\definecolor{cvprblue}{rgb}{0.21,0.49,0.74}
\usepackage[pagebackref,breaklinks,colorlinks,allcolors=cvprblue]{hyperref}

\def\confName{CVPR}
\def\confYear{2027}

\title{SMG-QA: A Benchmark for Fine-Grained Micro-Gesture Evolution Understanding with Large Vision-Language Models $^{\ref{aff}}$ }
\author{
    Jinsheng Wei,
    Zhaodi Xu,
    Haoyu Chen,
    Yante Li,
    Jialiang Sun,
    Guanming Lu,
    Guoying Zhao
}

\begin{document}

\maketitle

\footnotetext[1]{Jinsheng Wei, Zhaodi Xu, Jialiang Sun and Guanming Lu are with Nanjing University of Posts and Telecommunications;

Haoyu Chen and Guoying Zhao are with the Center for Machine Vision and Signal Analysis, University of Oulu;

Yante Li are with Agricultural Information Institute, Chinese Academy of Agricultural Sciences, Beijing, China. \label{aff}}

\input{sec/0_abstract}
\input{sec/1_intro}

\input{sec/2_related}

\input{sec/3_benchmark}
\input{sec/4_method}

\input{sec/5_experiments}
\input{sec/6_conclusion}

%
{
    \bibliographystyle{ieeenat_fullname}
    \bibliography{main}
}


\end{document}

%% file: preamble.tex
\usepackage{multirow}

%% file: sec/0_abstract.tex
\begin{abstract}
 Micro-gestures (MGs) are essential for decoding subtle emotional cues. MG semantics are largely embedded in their evolution. Despite recent advances in large Vision-Language Models (VLMs), their applications to MG analysis are predominantly confined to coarse action recognition. Without tailored benchmarks, it remains unclear whether VLMs can understand fine-grained MG evolution. To address this gap, we introduce SMG-QA, a benchmark specifically designed to evaluate fine-grained MG evolution understanding with VLMs. SMG-QA includes a dataset, SMG 2.0, which decomposes each MG into seven semantic dimensions that jointly specify its complete motion process, covering both macro-level motion attributes and micro-level hand details. SMG-QA contains 14,220 question-answer pairs and 3,365 single-choice questions, supporting both instruction-based fine-tuning and systematic evaluation. To enhance VLMs' sensitivity, we propose a SpatioTemporal Dynamic Cue-Guided fine-tuning framework that injects skeleton-derived motion intensity cues into visual tokens, guiding the model toward informative body regions and temporal changes, and also examine how each semantic dimension responds to dynamic cues. Extensive experiments on representative VLMs show that current models still struggle with fine-grained MG evolution understanding, while fine-tuning with SMG-QA and the proposed cue-guided framework improves overall performance. Source code and the dataset will be made available.
\end{abstract}


%% file: sec/1_intro.tex
\section{Introduction}
\label{sec:intro}

Micro-gestures (MGs) are subtle and spontaneous body movements elicited by emotional or cognitive stress, such as rubbing hands under pressure \cite{liu2021imigue, chen2023smg}. Unlike illustrative gestures, MGs are not intended to convey specific meanings but occur unconsciously in response to inner feelings. Thus, MGs tend to reveal a person's genuine emotional state even when it is deliberately concealed \cite{serge1995international, wei2025multi}. This involuntary nature makes MGs crucial cues for emotion analysis, with significant potential in applications such as psychological assessment, intelligent human--computer interaction, and medical diagnosis \cite{krakovsky2018artificial}.

\begin{figure}[t]
  \centering
  \includegraphics[width=\linewidth]{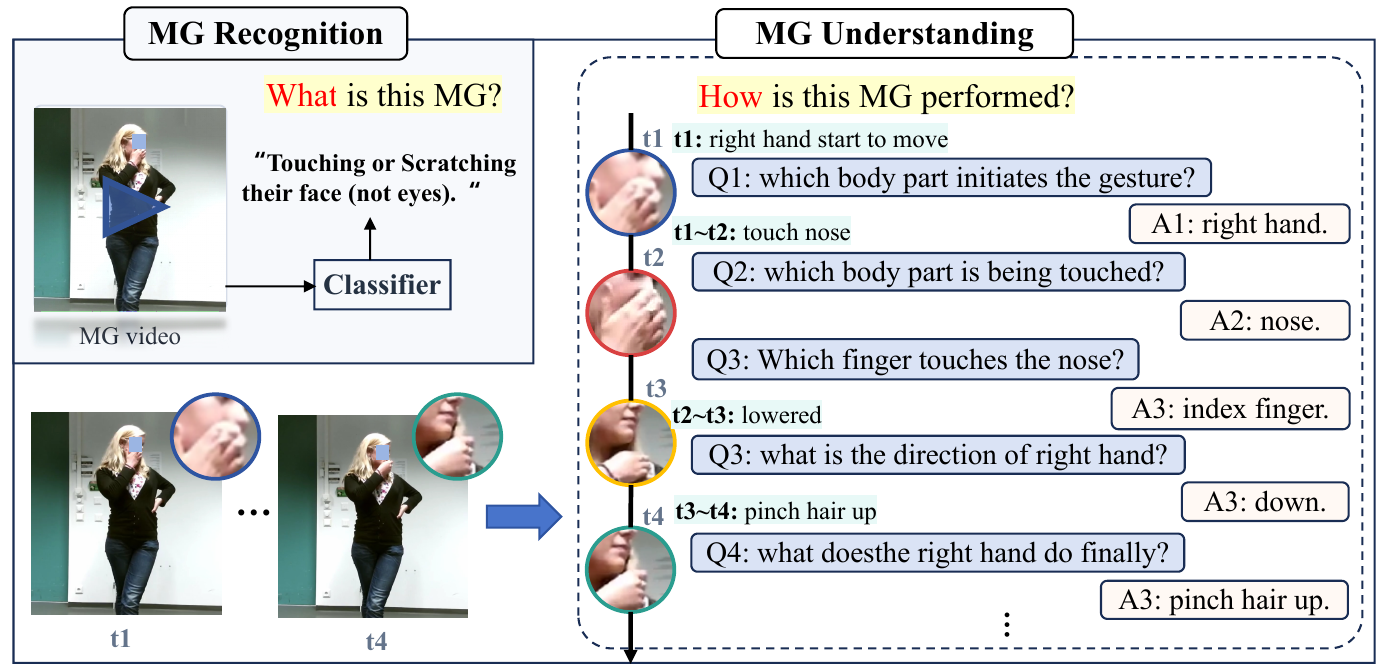}
  \caption{Comparison between category-level MG recognition and fine-grained MG understanding. Recognition assigns each MG a predefined category, whereas fine-grained understanding captures the underlying motion semantics within the gesture process.}
  \label{fig:motivation}
\end{figure}

MGs are often subtle, localized, and visually ambiguous \cite{shah2022efficient}. A slight change in the contacted region (e.g., the eye versus the eyebrow), a small and brief motion (e.g., a quick shoulder shrug), or two visually similar gestures with different meanings (e.g., holding versus crossing hands) can easily be overlooked or confused \cite{noroozi2018survey}. 
From a computer vision perspective, MG analysis is a highly challenging problem in fine-grained visual understanding. 

Existing studies formulate it as a recognition task that maps each gesture to a predefined gesture category \cite{shah2022efficient, huang2024multi, patapati2025clip, xia2025hybrid}. 
However, a category label only indicates the type of an MG, not how it is performed, as illustrated in Fig.~\ref{fig:motivation}, whereas the semantics of an MG are largely embedded in its fine-grained motion process. Subtle differences in the contact region, motion type, or tempo of a gesture can lead to distinct meanings \cite{pang2022individual}. For example, the same category "touching the face" may correspond to "gently touching the nose" or "vigorously scratching the cheek", whose differing motion patterns may reflect different psychological states. By collapsing an MG into a single label, classification discards exactly the cues that make MGs semantically informative. Therefore, reliable MG analysis requires models to go beyond category discrimination, and reason about the internal motion process within MGs, giving rise to the problem of fine-grained MG evolution understanding.


Achieving such understanding requires strong semantic reasoning over subtle visual dynamics, an ability that recent Vision-Language Models (VLMs) have demonstrated in general video understanding \cite{liu2023visual, zhang2023internlm, zhang2023video, li2023videochat, maaz2024video, wang2024qwen2}. By aligning visual content with natural language, VLMs offer a promising opportunity to advance MG analysis from category-level recognition to semantic-level understanding. However, existing VLMs and benchmarks mainly target macroscopic actions, scene-level events, or structured movements with salient motion patterns. Recently, MA-Bench \cite{li2026ma} organizes micro-action understanding hierarchically into perceptual recognition, relational comprehension, and interpretive reasoning, yet it remains aligned with existing benchmarks: neither takes the complete MG evolution as the object of understanding.  
Thus, whether current VLMs can perceive and reason about such fine-grained MG evolution semantics remains unclear, as existing works did not specifically produce a fine-grained decomposition of the complete MG motion process to form a benchmark that supports the evaluation of VLMs' ability in this task.
To fill this gap, we introduce SMG-QA, a benchmark for fine-grained MG evolution understanding with VLMs.         

Building SMG-QA involves a core challenge that requires detailed semantic annotations that finely describe how an MG is performed from beginning to end. Thus, this work annotates each MG clip in the SMG dataset \cite{chen2023smg} by decomposing MG evolution into seven semantic dimensions, thereby constructing a novel SMG 2.0 dataset. These dimensions include five macro-level motion attributes (initiator, receiver, direction, end state, and tempo) and two micro-level detailed attributes (motion type and hand detail), which can describe the complete MG evolution. These semantic dimensions provide a comprehensive expression of the MG motion process.


Beyond semantic annotation, fine-grained MG evolution understanding also requires VLMs to perceive subtle spatiotemporal variations. However, MGs usually involve low-amplitude motions occurring within localized regions and short temporal intervals, making their evolution cues difficult to capture from RGB videos alone. Existing VLMs are powerful in general video understanding but may overlook such subtle motion patterns without explicit motion guidance. To address this challenge, we propose a SpatioTemporal Dynamic Cue-Guided (STDCG) fine-tuning framework to fit MG's locality and low intensity. This work injects skeleton-derived spatiotemporal dynamic cues into visual tokens, where the spatial dynamic cues emphasize whole-body regions and are enhanced by inter-frame motion intensity to provide temporal dynamic cues, thereby emphasizing subtle moving parts. Also, the response relationship between these cues and the semantics of different dimensions is explored further.

 Overall, the main contributions are summarized:

\begin{itemize}
\item We introduce \textbf{SMG-QA}, a benchmark for evaluating fine-grained MG evolution understanding with VLMs, enabling systematic analysis of their capability to understand the complete motion process of subtle MGs.

\item We construct \textbf{SMG 2.0}, a semantically enriched dataset based on existing SMG videos. Each MG is annotated with seven semantic dimensions that cover MG evolution, resulting in 14,220 Q\&A pairs and 3,365 single-choice questions for instruction-based fine-tuning and systematic evaluation.

\item We propose a \textbf{STDCG} fine-tuning framework, which incorporates skeleton-derived dynamic cues to guide VLM's visual attention toward body regions with dense motion. Furthermore, we examine how each semantic dimension responds to this dynamic cue.

\item SMG-QA was evaluated on representative VLMs, including general video and action-related understanding models. The results show that existing VLMs struggle to understand the complete motion process of MG, and semantic perception across different dimensions conflicts during fine-tuning. Also, different semantic dimensions respond differently to the designed dynamic cues.
\end{itemize}

%% file: sec/2_related.tex
\section{Related Works}
\label{sec:RW}

\textbf{Micro-Gesture Understanding.}
Existing studies on MG analysis mainly focus on recognition.
Liu et al. \cite{liu2021imigue} explored representation learning and Partha et al. \cite{partha2025micro} improved temporal modeling with video Mamba. 
Skeleton-based approaches further exploit structural pose information to capture subtle motion dynamics. 
H2OFormer \cite{xia2025hybrid} introduced a hybrid skeleton representation that combines high-order motion information with topology-aware modeling to represent fine-grained body dynamics, while Motion Matters \cite{gu2025motion} enhanced subtle motion perception through motion-guided modulation to emphasize discriminative temporal variations. Recent multimodal methods combine visual and structural cues, where M2HEN \cite{huang2024multi} integrates multi-scale heterogeneous features and CLIP-MG \cite{patapati2025clip} leverages skeletal cues for vision-language alignment. The above methods remain recognition-oriented. Recently, Li et al. \cite{li2026ma} explored the fine-grained MG understanding, focusing on the perceptual recognition, relational comprehension,and interpretive reasoning task with macro-level. Unlike that, we focus on the whole MG evolution with finer-grained semantics, such as finger-level shapes and local motion types.

\noindent\textbf{Micro-Gesture Datasets.}
MG analysis has been supported by several benchmark datasets. SMG \cite{chen2023smg} provides spontaneous full-body MG videos along with RGB and skeleton modalities. iMiGUE \cite{liu2021imigue} contains upper-body videos of tennis players in post-match interviews and supports naturalistic MG and emotion analysis. Recently, MA-52 \cite{guo2024benchmarking} introduced a larger-scale full-body micro-action dataset, covering body-part-level annotations and action categories. These datasets have significantly advanced MG analysis by providing valuable visual videos and category-level annotations. Based on MA-52, Li et al. \cite{li2026ma} annotated micro-actions with the semantics of eight tasks that summarized them into three levels: recognition, understanding, and reasoning. Unlike the above work,
this work constructs SMG 2.0 by annotating each MG video with seven complementary semantic dimensions (initiator, receiver, direction,end state, tempo, motion type, and hand details), which describes more detailed and whole MG evolution.


\noindent\textbf{VLMs for Video Understanding.}
VLMs have achieved remarkable progress in video understanding. Representative models, e.g., Video-LLaVA \cite{lin2024video}, Video-CCAM \cite{fei2024video}, and Video-ChatGPT \cite{maaz2024video}, perform cross-modal modeling to support video reasoning. Recent approaches further improve temporal perception and long-video understanding. LLaVA-OneVision \cite{li2024llava} enhances spatiotemporal modeling across diverse visual tasks, while SF2T \cite{hu2025sf2t} explores fragment-level self-supervised fine-tuning to enhance local temporal semantics. 
Recently, MotionChat \cite{du2026motionsight} understands motion properties and ways, while LLaVAction \cite{qi2026llavaction} understands action categories and semantics based on multimodal large models. 
Beyond general and action-related video understanding,
MA-Bench \cite{li2026ma} introduces a benchmark with structured question-answer evaluation to assess MLLMs on fine-grained micro-action perception and reasoning. 

Our work and MA-Bench are both oriented to micro-action understanding, the difference are in tasks (complete evolution understanding), assessments (single-choice questions with strong interference items), granularity (finger-level details and complete decomposition of MG processes) and others. See supplementary materials for details.



%% file: sec/3_benchmark.tex
\section{SMG-QA Benchmark}
\label{sec:formatting}

SMG-QA extends the original SMG dataset by introducing structured semantic annotations and vision-language question-answering tasks, enabling both instruction-based fine-tuning and systematic evaluation. This section introduces SMG 2.0, definitions of the seven dimensions, annotation pipeline, and the benchmark evaluation protocol.

\subsection{SMG 2.0 vs. SMG}

\begin{figure}[t]
  \centering
   \includegraphics[width=\linewidth]{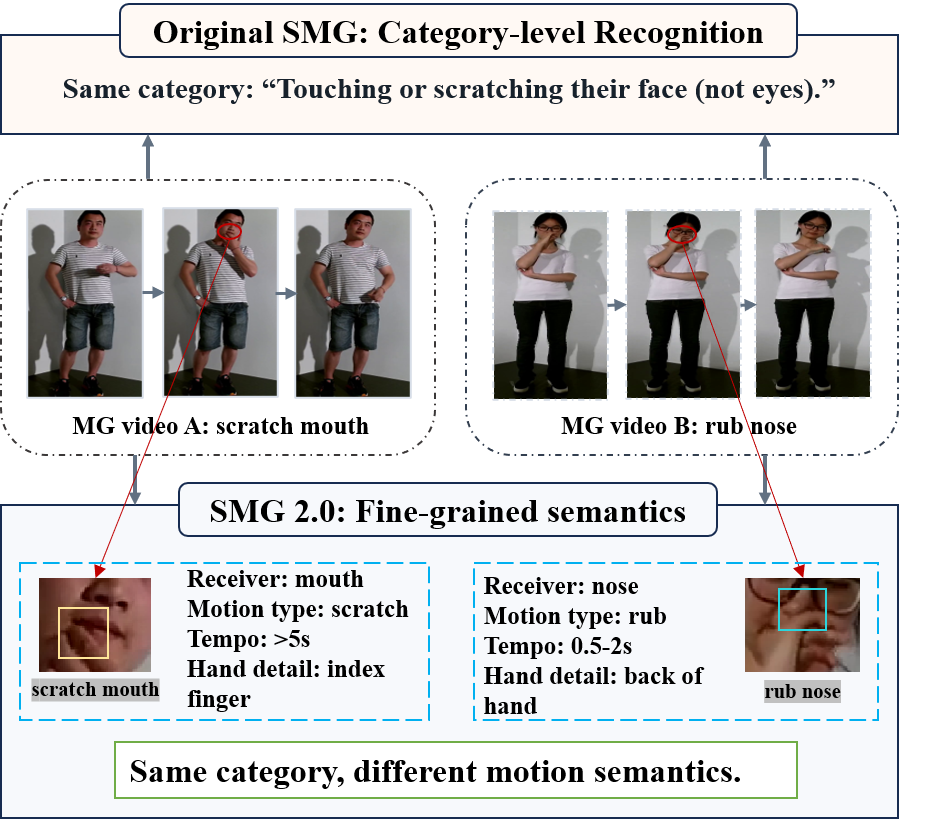}

   \caption{Comparison of original SMG and SMG 2.0. The SMG assigns the two videos to the same MG category, whereas SMG 2.0 distinguishes their motion processes through fine-grained semantic attributes, e.g., receiver, tempo and hand details.}
   
   \label{fig:SMG_vs_SMG2.0}
\end{figure}

The original SMG dataset provides category-level annotations for spontaneous MG videos.
As illustrated in Fig.~\ref{fig:SMG_vs_SMG2.0}, MG videos belonging to the same category may exhibit distinct execution processes, such as different initiating \& receiving body parts, end status, hand detail or temporal characteristics. 
SMG-QA extends the original SMG dataset into SMG 2.0 by introducing a structured semantic representation for each MG video. SMG 2.0 decomposes each MG into seven complementary semantic dimensions, providing a detailed description of its motion process. Based on these annotations, SMG-QA formulates fine-grained MG evolution understanding as a vision-language question-answering task for systematic VLM evaluation.

\subsection{Fine-Grained Semantic Dimensions}

\begin{figure*}[t]
  \centering
   \includegraphics[width=0.9\linewidth]{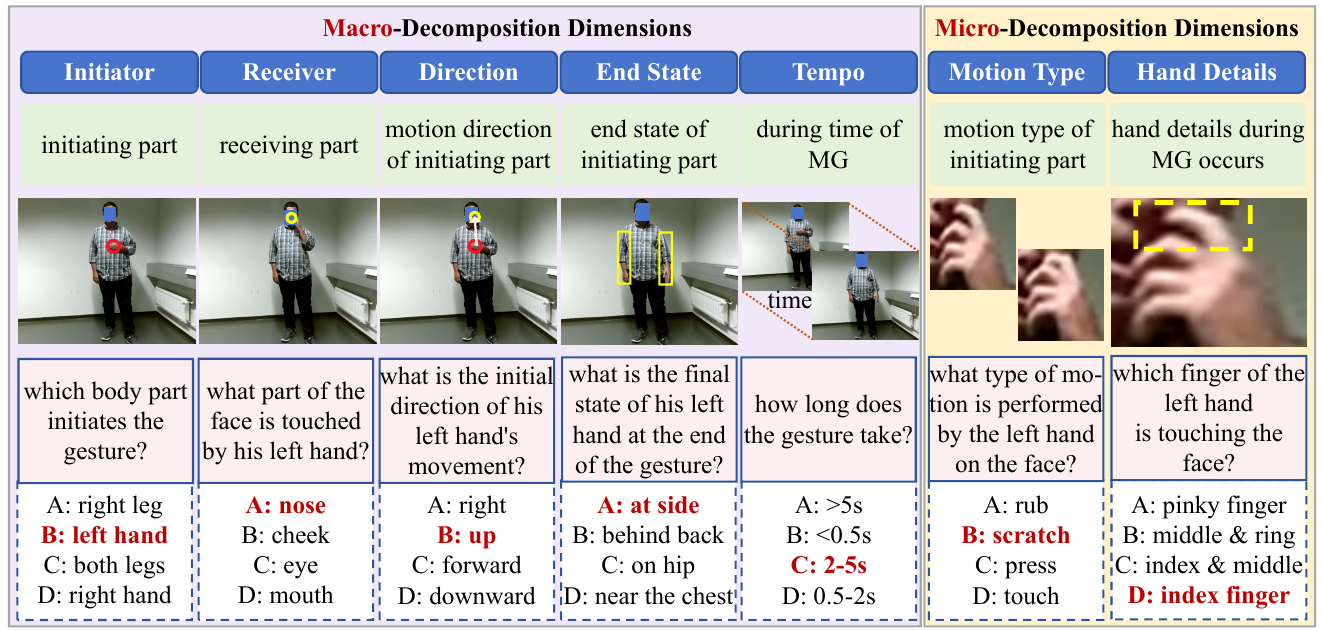}

   \caption{Examples of single-choice questions in SMG-QA, covering the seven semantic dimensions of MGs.}
   \label{fig:dimension}
\end{figure*}

As illustrated in Fig.~\ref{fig:dimension}, each MG is decomposed into seven complementary dimensions, which are further divided into macro-decomposition and micro-decomposition.

\textbf{Macro-Decomposition.}
Macro-decomposition captures the macroscopic structure and temporal characteristics of the whole MG evolution, including initiator, receiver, direction, end state, and tempo. The initiator represents the body part that initiates the movement, while the receiver indicates the target body region involved in the interaction. Direction describes the primary movement orientation of the gesture. End state represents the final posture after the motion is completed, and tempo characterizes the duration of the gesture. Due to the fixed frame-number, the duration can represent its tempo. The tempo semantics in fixed frames are reflected in the distribution and relationship between the initiation, maintenance, and termination frames of an MG, which also is reflected in experiments.
\textbf{Micro-Decomposition.}
Micro-decomposition focuses on local motion details that are difficult to distinguish from macroscopic observations. Thus, annotating this dimension is time-consuming and challenging. It contains motion type and hand details. Motion type describes the specific movement pattern of the initiating body part, such as touching, rubbing, or scratching. Hand details represent fine-grained hand configurations (even finger-level), such as contacting fingers. These dimensions provide finer-grained description for MG motion process to finely understand visually similar MGs with different execution patterns.

Together, the seven semantic dimensions provide a structured description of MG evolution from global motion organization to local hand details, which enables SMG-QA to evaluate VLMs in a diagnostic manner by identifying their strengths and limitations across different semantic aspects.

\subsection{Annotation Flow}

Constructing such annotations for MG videos is challenging due to subtle motion variations and the ambiguity of natural language descriptions. To ensure annotation consistency and reliability, we adopt a human-in-the-loop annotation pipeline consisting of four stages: attribute vocabulary construction, coarse Q\&A generation, manual review with cross-review, and single-choice question construction.

\textbf{Attribute Vocabulary Construction.}
For each semantic dimension, we construct a dedicated attribute vocabulary that covers diverse possible attributes within the corresponding semantic space. These vocabularies constrain the annotation space, reduce ambiguity caused by different linguistic expressions, and provide consistent references for both automatic generation and human refinement.

\textbf{Coarse Q\&A Generation.}
Given an MG video and its original category label, we employ Gemini 2.5 Pro to generate preliminary question-answer pairs according to the predefined semantic dimensions and attribute vocabularies. During generation, constraints are applied to ensure that the questions remain concise, action-focused, and consistent with the target semantic dimension.

\textbf{Manual Review.}
Since automatically generated annotations may contain inaccurate or ambiguous descriptions, 
all generated Q\&A pairs are manually verified by five reviewers who have received specialized training in MG understanding. The review covers the entire dataset, with each Q\&A pair checked by three reviewers through no-overlap cross-review. Reviewers inspect the corresponding videos and revise inaccurate or ambiguous descriptions to ensure that the annotations faithfully reflect the observed motion semantics. All questions associated with the same video are reviewed together to maintain video context and reduce repeated viewing. Disagreements are adjudicated by all reviewers together.

\textbf{Single-Choice Question Construction.}
Single-choice questions are generated from the verified Q\&A annotations for standardized evaluation. The verified answer is selected as the correct option, while distractors are generated based on the attribute vocabularies and further refined through human review. Distractors that are semantically equivalent to the correct answer or unrelated to the question are removed to ensure evaluation reliability. 

\begin{figure*}[t]
  \centering
  \includegraphics[width=0.9\textwidth]{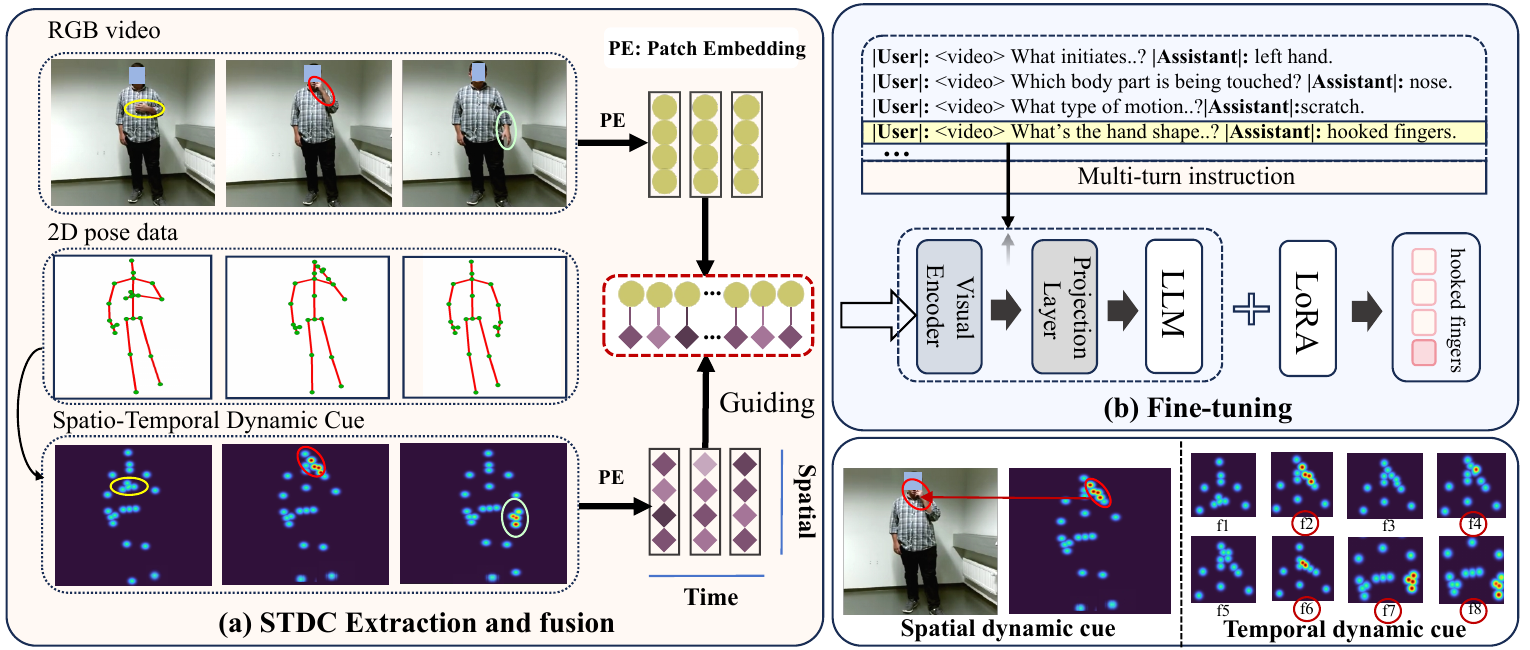}
  \caption{Overview of the proposed STDCG fine-tuning framework. The framework extracts spatiotemporal dynamic cues from 2D pose sequences and integrates them with RGB visual features to provide fine-grained motion guidance for VLM fine-tuning.}
  \label{fig:STDC}
\end{figure*}
\subsection{Benchmark Statistics and Evaluation Protocol}

SMG-QA consists of 14,220 question-answer (Q\&A) pairs and 3,365 single-choice questions, constructed from the semantic annotations in SMG 2.0. The dimension-wise distributions of  Q\&A pairs and single-choice questions are provided in the supplementary material. We follow the subject-independent split of the SMG dataset: training videos are used only to construct the Q\&A pairs for fine-tuning, whereas the 3,365 evaluation questions are constructed from 637 held-out videos. Thus, no video or subject is shared between fine-tuning and evaluation. 

By supporting training and evaluation, SMG-QA enables a comprehensive analysis of VLMs across different semantic dimensions. Besides overall performance, the benchmark provides macro- \& micro-decomposition-level and single-dimension-level evaluation to identify the specific semantic capabilities and limitations of current models.







%% file: sec/4_method.tex
\section{STDCG Fine-Tuning Framework}

For the downstream task, existing works \cite{li2026ma} rely on fine-tuning existing VLMs to understand videos, improving the performance. Inspired by these works, we adopt MG videos and Q\&A in SMG 2.0 to fine-tune the mainstream VLMs and achieve a fine-grained MG evolution understanding.

\begin{table*}[t]
\caption{Comparison of different VLMs on SMG-QA under zero-shot and fine-tuning settings. AR: Action-Related. Macro Avg. and Micro Avg. are computed based on the number of questions in each semantic dimension.}
\centering
\small
\setlength{\tabcolsep}{0.5pt}
\begin{tabular}{cc ccccc c cc c c}
\toprule

\multirow{2}{*}{\textbf{Type}}
&
\multirow{2}{*}{\textbf{Model}}
&
\multicolumn{6}{c}{\textbf{Macro-Decomposition Dimensions}}
&
\multicolumn{3}{c}{\textbf{Micro-Decomposition Dimensions}}
&
\multirow{2}{*}{\textbf{Overall Avg.}}
\\

\cmidrule(lr){3-8}
\cmidrule(lr){9-11}

&
&
initiator
& receiver
& direction
& end\_state
& tempo
& \textbf{Macro Avg.}
& motion\_type
& hand\_shape
& \textbf{Micro Avg.}
&
\\

\midrule

\multirow{6}{*}{General}
& InternVL3-8B
&32.52&53.85&42.74&51.65&25.27&38.29
&61.49&59.11&60.90&43.80\\

&Qwen3-VL-8B
&52.10&\textbf{76.92}&42.58&73.31&43.17&53.26
&\textbf{62.46}&\textbf{73.89}&\textbf{65.29}&56.20\\

&LLaVA-OV-8B
&44.98&56.41&38.50&49.92&35.16&42.37
&46.76&62.56&50.67&44.40\\

&MiniCPM-V-4.5
&\textbf{55.50}&74.36&35.73&58.08&40.35&47.88
&49.35&66.01&53.47&49.24\\

&LLaVA-V-7B
&35.44&28.21&39.48&37.52&41.29&38.29
&50.49&45.32&49.21&40.95\\
&Gemini 2.5 Pro
&50.16&\textbf{76.92}&49.92&\textbf{82.73}&38.93&\textbf{55.86}
&58.41&63.05&59.56&\textbf{56.76}\\

\midrule

\multirow{4}{*}{AR}
&MotionChat
&31.88&48.72&39.31&33.75&31.40&34.28
&38.83&52.71&42.26&36.23\\

&MotionChat+SFT
&40.45&64.10&\textbf{53.18}&39.87&\textbf{58.24}&48.19
&57.93&59.11&58.22&50.64\\

&LLaVAction
&35.44&46.15&47.63&58.24&35.79&44.34
&44.50&63.05&49.09&45.50\\

&LLaVAction+SFT
&41.91&41.03&50.24&60.13&57.93&52.48
&60.84&63.55&61.51&54.68\\


\midrule
\multicolumn{2}{c}{Human Agents}
&97.25 &97.44 &94.45& 95.60& 90.42&95.03
& 92.88& 94.09&93.49&94.18
\\
\bottomrule
\end{tabular}
\label{tab:all_vlm_comparison}
\end{table*}

\subsection{Spatiotemporal Dynamic Cue}
MG has a low movement intensity, which makes the model prone to overlooking crucial details, especially in the analysis of micro-decomposition dimensions. As shown in Figure~\ref{fig:STDC}, this paper designs spatiotemporal dynamic cues to guide the model to focus on these subtle actions and avoid interference from irrelevant information.

As is well known, the motion of skeletons is consistent with that of corresponding limbs. Therefore, we utilize the movement information of skeletons to provide spatiotemporal dynamic cues for the visual encoder. We divide spatiotemporal dynamic cues into two parts, namely spatial dynamic cues and temporal dynamic cues. For spatial cues, we set the cue intensity of all skeletons in each frame to 1, preserving spatial structural information. This cue can guide the model to focus on body parts. Also, the motion intensity of corresponding skeletons between consecutive frames serves as a temporal dynamic cue, and its intensity is determined by the movement distance. This cue can guide the model to focus more on the body parts with subtle motion.


Suppose that $\mathrm{M}$ frames are extracted from the MG video clip, and the $n$-th joint of the $m$-th frame is $J_n^m(x_n^m,y_n^m)$, where $x_n^m$ and $y_n^m$ are horizontal and vertical coordinates, $n=1,2, ..., \mathrm{N}$ ($\mathrm{N}$ is the joint number); $m=1,2, ..., \mathrm{M}$. Then, the cue intensity of the joint point $J_n^m$ is expressed as $\mathrm{CI}_n^m$. As mentioned above, the cue intensity $\mathrm{CI}$ is divided into spatial cue intensity $\mathrm{CIS}$ and temporal cue intensity $\mathrm{CIT}$, which are defined as follows.
\begin{equation}
\begin{cases}
& \mathrm{CIS}_n^m=1\\
& \mathrm{CIT}_n^m=\sqrt{(x_n^m-x_n^{m-1})^2+(y_n^m-y_n^{m-1})^2}
\label{eq:CIst}
\end{cases}
\end{equation}
where $\mathrm{CIT}_n^1$=0. Then, the final $CI_n^m$ is:
\begin{equation}
\begin{split}
& \mathrm{CI}_n^m=\mathrm{CIS}_n^m +\mathrm{CIT}_n^m.
\label{eq:CI}
\end{split}
\end{equation}

We generate a Gaussian spot around joint $J_n^m$, and the pixel value $G(x,y)$ corresponding to the pixel $P(x,y)$ around $J_n^m$ is defined as:

\begin{equation}
    G(x, y) =\mathrm{CI}_n^m \exp\left(-\frac{(x-x_n^m)^2 + (y-y_n^m)^2}{2\sigma^2}\right),
    \label{eq:gb}
\end{equation}
where $\sigma$ controls the size of the light spot. 

Each node generates Gaussian light spots. As a result, the original M frames can generate M frames of Gaussian spot maps as spatiotemporal dynamic cue maps $\mathrm{H_{st}}$.

\subsection{Fine-Tuning Guiding}

After passing through a shared visual encoder, the STD cue map and RGB videos are encoded as STD cue and RGB tokens, respectively.
In Figure~\ref{fig:STDC}, STD cue tokens ($K_c$) are injected into RGB tokens ($K_a$) by weighting to obtain a STD based visual token $K_V \in \mathbb{R}^{f \times d}$:
\begin{equation}
    K_V =(1-\Delta)K_a+\Delta K_c,
    \label{eq:KV}
\end{equation}
where $\Delta$ is a trade-off parameter. During fine-tuning,  cue-based visual features $K_V$ serve as a guide for VLM to focus on body parts rich in spatiotemporal dynamic information, assisting VLMs in understanding MG motion processes. 

%% file: sec/5_experiments.tex
\section{Experiments}


\subsection{Experimental Setup}

We evaluate representative VLMs on SMG-QA benchmark to investigate their capability in fine-grained MG evolution understanding. Under zero-shot setting, this work evaluated six general-purpose VLMs: InternVL3-8B \cite{chen2024internvl}, Qwen3-VL-8B \cite{yang2025qwen3}, LLaVA-OneVision-1.5-8B (LLaVA-OV-8B) \cite{li2024llava}, MiniCPM-V-4.5 \cite{yu2025minicpm}, LLaVA-Video-7B-Qwen2 (LLaVA-V-7B) \cite{zhang2024video}, and Gemini 2.5 Pro \cite{comanici2025gemini} and two action-related VLMs: MotionChat \cite{du2026motionsight} and LLaVAction \cite{qi2026llavaction}. 

For quantitative evaluation, we use the multiple-choice questions in SMG-QA and report accuracy over seven semantic dimensions. For fine-tuning experiments, InternVL3-8B and Qwen3-VL-8B are selected as representative models. Both models are fine-tuned using LoRA-based parameter-efficient tuning under the same training settings to ensure a fair comparison.
For each video, we uniformly sample eight frames as visual input. All fine-tuning experiments are conducted on a single NVIDIA A100 40GB GPU with identical hardware configurations.

\begin{table*}[t]
  \caption{Comparison of Base, supervised fine-tuning (SFT), and independent learning strategy (ILS), and STDCG on SMG-QA.}
  \centering
\small
  \setlength{\tabcolsep}{0.4pt}
  \begin{tabular}{c c ccccc c cc c c}
    \toprule
    \multirow[c]{2}{*}{\textbf{Model}} &
    \multirow[c]{2}{*}{\textbf{Method}} &
    \multicolumn{6}{c}{\textbf{Macro-Decomposition Dimensions}} &
    \multicolumn{3}{c}{\textbf{Micro-Decomposition Dimensions}} &
    \multirow[c]{2}{*}{\textbf{Overall Avg.}}\\
    \cmidrule(lr){3-8}\cmidrule(lr){9-11}
     &  &
     initiator & receiver & direction & end\_state & tempo &
     \textbf{Macro Avg.} &
     motion\_type & hand\_shape &
     \textbf{Micro Avg.} &
     \\    
    \midrule

    \multirow{4}{*}{InternVL3-8B}
      & Base
      & 32.52 & 53.85 & 42.74 & 51.65 & 25.27 & 38.29
      &61.49 & 59.11 & 60.90 & 43.80 \\
      & SFT
      & 62.46 &71.79 & 45.02 & 74.73 & 64.52 & 61.99
      & 41.42 & 56.16 & 45.07 & 57.86 \\
      &ILS*      & 67.31 & 71.79 &  \textbf{48.61} &  78.96 & 61.38 & 64.31
      &  \textbf{65.70} & \textbf{72.91} &  \textbf{67.48} &\textbf{65.08} \\
      & STDCG
      & \textbf{69.26} & \textbf{74.36} & 45.84 & \textbf{84.93} & \textbf{65.62} & \textbf{66.71}
      & 50.81 & 69.46 & 55.42 & 63.95 \\
    \midrule

    \multirow{4}{*}{Qwen3-VL-8B}
      & Base
      & 52.10 & 76.92 & 42.58 & 73.31 & 43.17 & 53.26
      & 62.46 & 73.89 & 65.29 & 56.20 \\
      & SFT
      & 52.91 & \textbf{79.49} & 45.35 & 76.92 & 49.61 & 56.68
      & 69.90 & 75.86 & 71.38 & 60.27 \\
      &ILS*   &63.43 &  \textbf{79.49} & \textbf{47.47} &80.06  & 46.15 & 59.67
      &  \textbf{70.23} & 77.83 & \textbf{72.11} &  \textbf{62.70} \\
      & STDCG
      & \textbf{68.93} & 76.92 & 45.51 & \textbf{83.67} & \textbf{53.22} & \textbf{63.17}
      & 54.85 & \textbf{79.80} & 61.02 & 62.64 \\
    \bottomrule

  \end{tabular}

  \label{tab:DFT}
\end{table*}

\subsection{Zero-shot Evaluation of VLMs}

Table~\ref{tab:all_vlm_comparison} reports the zero-shot performance of six general VLMs on SMG-QA. All models exhibit limited capability in fine-grained MG evolution understanding, demonstrating the challenge of this task. Also, Gemini 2.5 Pro achieves the highest overall accuracy (56.76\%), closely followed by Qwen3-VL-8B (56.20\%), while LLaVA-V-7B obtains the lowest accuracy.
Further observation of 7 semantic dimensions reveals that the optimal model does not necessarily have a consistent advantage in all dimensions, such as LLaVA-V-7B being better than Gemini 2.5 Pro for tempo. This indicates that SMG-QA can provide a more comprehensive evaluation of MG evolution semantics for VLMs.

Although the performance are improved after using the STDCG framework (43.80 to 63.95 for InternVL3-8B), comparing with human agents (94.18), existing VLMs, including STDCG-based VLMs, are highly challenging in understanding MG evolution. It reflects the important significance of SMG-QA in promoting the development of MG evolution understanding.


Overall, current VLMs lack sufficient ability to comprehensively understand MGs and validate the necessity of SMG-QA as a benchmark for MG evolution analysis.

\subsection{Comparison with Motion-oriented VLMs}

To further investigate whether VLMs specifically designed for action understanding can handle fine-grained MG evolution semantics, we evaluate two action-related VLMs, MotionChat and LLaVAction, on SMG-QA. As shown in Table~\ref{tab:all_vlm_comparison}, both models achieve limited performance under the zero-shot setting, with overall accuracies of 36.23\% and 45.50\%, respectively. 
Furthermore, the two VLMs were even worse than general models, e.g., MotionChat(36.23) VS LLaVA-V-7B(40.95). It indicates that VLMs for other action semantics cannot be effectively applied in the MG field, especially in fine-grained evolution, which also reflects the importance of SMG-QA as a benchmark.

After fine-tuning with SMG-QA, MotionChat and LLaVAction improve to 50.64\% and 54.68\%, demonstrating that fine-tuning VLMs alone, without architectural improvements, yields only limited gains. Overall, the remaining performance gap with human agents indicates that accurately capturing subtle motion cues still requires dedicated design and guidance beyond semantic supervision.

\subsection{Effectiveness of Basic Supervised Fine-tuning}
To evaluate the VLM's ability in MG motion process analysis after fine-tuning, we compare the results before and after LoRA fine-tuning on SMG-QA. Based on the zero-shot results, Qwen3-VL-8B and InternVL3-8B are selected as representative models with different baseline capabilities.


SFT uses the annotated QA pairs in SMG-QA to fine-tune VLMs. In Table~\ref{tab:DFT}, compared with Base models (without fine-tuning), SFT improves the overall performance of both InternVL3-8B and Qwen3-VL-8B, increasing the accuracy from 43.80\% to 57.86\% and from 56.20\% to 60.27\%, respectively. The improvements demonstrate that fine-grained semantic annotations can effectively adapt general VLMs toward MG motion process understanding. 

Furthermore, at macro-decomposition dimensions, both VLMs achieve consistent improvement, while at the micro-decomposition dimensions, there has been no consistent improvement between the two VLMs. This difference may be due to the fact that micro-level dimensions are more challenging than macro-level dimensions, and macro-level dimension semantics suppress the VLM's ability to understand micro-dimension semantics when optimizing both dimensions simultaneously. To validate this, we further fine-tune each dimension separately (ILS). In Table~\ref{tab:DFT}, for micro-level dimensions, ILS is consistently superior to Base and SFT, which demonstrates the competitive relationship of the two levels of semantics. How to overcome this competitive relationship is a valuable research problem for future work.

Interestingly, for the tempo dimension, SFT outperforms ILS, which may be because tempo depends on the entire macro-level process. SFT simultaneously fine-tunes other macro-level dimensions, e.g., initiator, receiver and end state. However, ILS only relies on tempo annotation to understand, which lacks understanding of the entire macro process and limits performance in understanding tempo.


\subsubsection{Effectiveness of STDCG Framework}
Compared with SFT, STDCG further improves overall performance. As shown in Table~\ref{tab:DFT}, STDCG improves the overall accuracy, e.g., InternVL3-8B from 57.86\% to 63.95\%. The gains are most evident in the macro-level dimensions, whereas the changes in micro-level performance vary between models. This indicates that VLM provides a positive response to spatiotemporal dynamic cues in macro-level semantic understanding, while having an unstable response to more detailed micro-level semantics. The cues emphasize the location of the movement parts, which can better guide the model to focus on the macro-process of the entire MG evolution. But, for more detailed hand motion\_type, this cue does not play a role and even leads to performance degradation due to optimization competition. 
Notably, in terms of hand\_shape dimension, macro-level dimension and overall performance, this cue has played a positive role.

Overall, STDCG framework is effective in improving VLM's ability to understand the whole MG evolution; dynamic cues can guide VLMs to provide stable and positive responses for macro semantics, but the responses to micro semantics are not stable. 

\begin{figure*}[t]
  \centering
  \includegraphics[width=0.8\textwidth]{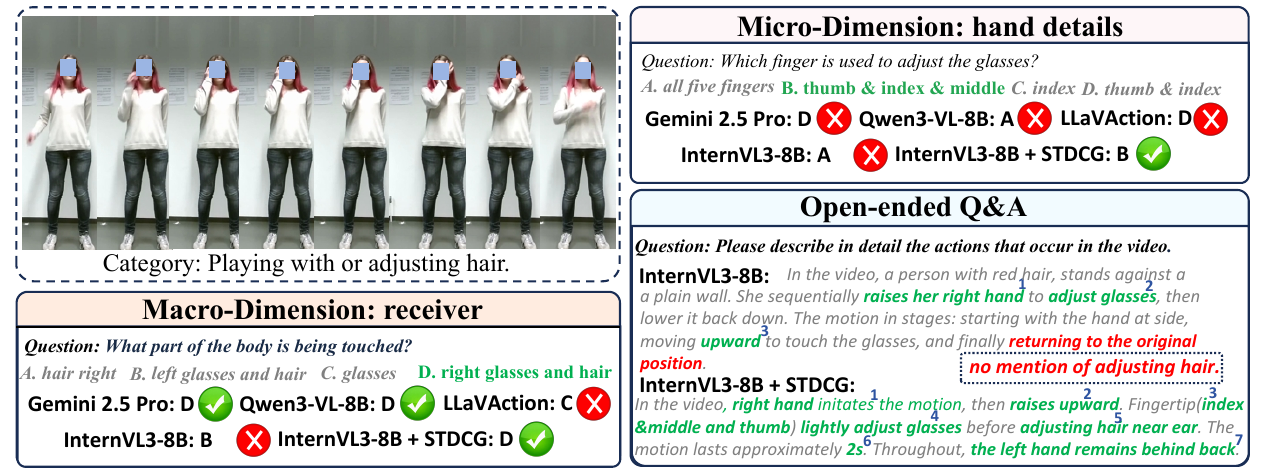}
  \caption{Qualitative analysis of VLM inference results on SMG-QA, based on macro- and micro-level semantic questions.
  }
  \label{fig:qualitative}
\end{figure*}

\subsection{Inference Results Comparison}

To provide an intuitive comparison of model behaviors, we visualize representative inference results on SMG-QA in Figure~\ref{fig:qualitative}. The examples include macro-level and micro-level semantic questions, covering body-part interactions and hand-level details. 
It turns out that some VLMs can achieve understanding of the receiving part, such as touching glasses and hair, and even achieving left or right location understanding. Importantly, positive models can make correct judgments under the interference of subset (only glasses or hair) and opposite direction (left) interference options. Similarly, under the interference terms of subsets and entire sets (five fingers), InterVL3-8B+STDCG also correctly understand which fingers touch the glasses, which fully reflects VLM's understanding of MG details and is also one of the uniqueness of this benchmark.
Furthermore, in open-ended Q\&A setting, the InternVL3-8B cannot fully understand the entire motion process, but after fine-tuning, the STDCG framework can understand the entire action evolution of the MG instance, providing a more comprehensive and fine-grained understanding.
Overall, different from existing benchmarks, SMG-QA provides a benchmark for fine-grained MG evolution understanding, including finger-level details, which can be used to evaluate the capabilities of VLMs in this dimension under interference options.



\subsection{Parameter Sensitivity Evaluation}

In the STDCG framework, the $\Delta$ controls the injection intensity of skeleton-derived dynamic cues. Table~\ref{tab:delta_results_simplified} reports the performance under different $\Delta$ values. The model achieves the best performance when $\Delta=0.3$, while larger fusion weights lead to performance degradation. This indicates that directly increasing the intensity of motion cues does not necessarily improve performance. As RGB provides rich appearance information, dynamic cues are more effective when serving as complementary motion guidance, rather than replacing or competing with visual evidence.

\begin{table}[t]
  \centering
    \caption{Sensitivity analysis of the fusion coefficient $\Delta$.}
  \begin{tabular}{l c c c}
    \toprule
    \textbf{$\Delta$} & \textbf{Macro Avg.} & \textbf{Micro Avg.} & \textbf{Overall Avg.} \\
    \midrule
    0.1 & 61.32 & 58.59 & 60.65 \\
    0.2 & 62.76 & 60.17 & 62.13 \\
    0.3 & \textbf{63.17} & \textbf{61.02} & \textbf{62.64} \\
    0.4 & 61.71 & 59.20 & 61.10 \\ 
    0.5 & 60.38 & 57.99 & 59.79 \\
    \bottomrule
  \end{tabular}

  \label{tab:delta_results_simplified}
\end{table}

\subsection{Robustness Analysis for Skeleton-based Cues}

To evaluate the robustness of STDCG against imperfect motion cues, we introduce two skeleton perturbations, including random jitter and partial occlusion. As shown in Table~\ref{tab:robustness_simplified}, STDCG maintains stable performance under both perturbations. Compared with the clean setting, random jitter causes only a slight decrease from 63.95\% to 62.20\%, while occlusion results in a larger but still limited degradation to 61.10\%. These results indicate that STDCG does not rely on exact skeleton positions, and dynamic cues only serve as an auxiliary role to enhance the perceptual ability of VLMs.


\begin{table}[t]
  \centering
    \caption{Robustness analysis under skeleton perturbations.}
  \begin{tabular}{l c c c}
    \toprule
    \textbf{Setting} & \textbf{Macro Avg.} & \textbf{Micro Avg.} & \textbf{Overall Avg.} \\
    \midrule
    Clean     & \textbf{66.71} & \textbf{55.42} & \textbf{63.95} \\
    Jitter    & 66.12 & 50.06 & 62.20 \\
    Occlusion & 65.41 & 47.75 & 61.10 \\
    \bottomrule
  \end{tabular}

  \label{tab:robustness_simplified}
\end{table}

%% file: sec/6_conclusion.tex
\section{Conclusion}
This paper introduces SMG-QA, a benchmark for fine-grained MG evolution understanding with VLMs, and SMG 2.0, a dataset based on a seven-dimensional semantic decomposition that supports systematic MG motion process analysis. We further present STDCG, which introduces spatiotemporal dynamic cues to help VLMs capture subtle yet discriminative motion patterns. 
Experiments show that SMG-QA reveals limitations of current VLMs in subtle motion reasoning and that supervised fine-tuning on this benchmark improves performance across MG-related tasks. STDCG further guides VLMs toward subtle dynamic information. Dynamic cues provide gains for overall performance and a stable positive-response for macro-level semantics, but an unstable response for micro-level semantics. This work establishes a new paradigm that analyzes the complete MG evolution in fine-grained patterns and offers a foundation for future research on subtle human behavior and video understanding.